\documentclass{article}

\usepackage{adjustbox}
\usepackage{longtable}

\usepackage{arxiv}

\usepackage{bm}
\usepackage{amssymb,amsthm,mathtools}

\usepackage[utf8]{inputenc}
\usepackage[T1]{fontenc}
\DeclareUnicodeCharacter{2264}{\ensuremath{\leq}}
\usepackage{url}
\usepackage{booktabs}
\usepackage{amsfonts}
\usepackage{nicefrac}
\usepackage{microtype}
\usepackage{multirow}
\usepackage{xcolor}
\usepackage{enumitem}
\usepackage{graphicx}
\usepackage{orcidlink}
\usepackage[most]{tcolorbox}
\usepackage{array}
\newcolumntype{R}[1]{>{\raggedleft\arraybackslash}p{#1}}
\newcolumntype{L}[1]{>{\raggedright\arraybackslash}p{#1}}

\usepackage[numbers]{natbib}
\usepackage{caption}
\usepackage{amsmath}
\usepackage{rotating}
\usepackage{float}
\usepackage{placeins}
\usepackage{fvextra}
\usepackage{xurl}
\makeatletter
\renewcommand{\footnotesize}{\@setfontsize\footnotesize{8pt}{10pt}}
\makeatother

\makeatletter
\renewcommand{\scriptsize}{\@setfontsize\scriptsize{7pt}{9pt}}
\makeatother

\definecolor{VUB_blauw}{rgb}{0.1529, 0.2667, 0.5529}
\usepackage{hyperref}
\hypersetup{
    colorlinks,%
    citecolor=VUB_blauw,%
    filecolor=VUB_blauw,%
    linkcolor=VUB_blauw,%
    urlcolor=VUB_blauw,%
    pdftitle={Large language models cite what they can find and read},%
    pdfauthor={Andres Algaba, Ines Costa Carrapico, Bert Verbruggen, Brecht Verbeken, Vincent Ginis},%
    pdfsubject={Source access and citation in LLM-written policy briefs},%
    pdfkeywords={large language models, citation, source selection, science for policy}
}

\title{Large language models cite what \\ they can find and read}
\runningtitle{Large language models cite what they can find and read}

\author{
  Andres Algaba\textsuperscript{1,2,*} \\
  \orcidlinkc{0000-0002-0532-3066} \\
  \And
  Ines Costa Carrapico\textsuperscript{3} \\
  \And
  Bert Verbruggen\textsuperscript{1,2} \\
  \orcidlinkc{0000-0001-9776-2420} \\
  \AND
  Brecht Verbeken\textsuperscript{1,2}\\
  \orcidlinkc{0000-0002-7506-3298}\\
  \And
  Vincent Ginis\textsuperscript{1,2,4} \\
  \orcidlinkc{0000-0003-0063-9608} \\
  \and
  \textsuperscript{1}Data Analytics Lab, Vrije Universiteit Brussel, Pleinlaan 5, 1050 Brussels, Belgium \\
  \textsuperscript{2}imec-SMIT, Vrije Universiteit Brussel, Pleinlaan 9, 1050 Brussels, Belgium \\
  \textsuperscript{3}European Commission, Joint Research Centre (JRC) \\
  \textsuperscript{4}School of Engineering and Applied Sciences, Harvard University, Cambridge, Massachusetts 02138, USA \\
  \textsuperscript{*}Corresponding author: \href{mailto:andres.algaba@vub.be}{andres.algaba@vub.be}
}

\renewcommand{\today}{December 4, 2026}

\begin{document}

\maketitle
\thispagestyle{plain}

\begin{abstract}

The bibliography of a policy brief gives readers a starting point for checking its claims. How do large language models choose which sources to include? We traced 80 briefs written by GPT-5.5 and Claude Opus~4.8 on 20 tasks from the European Commission's Joint Research Centre. On the same task, the two systems' bibliographies shared, on average, only 4.6\% of the sources that either cited. For an individual brief, the share of references that we could match from the professional document on the same task averaged 13.3\% for GPT-5.5 and 14.2\% for Claude. We then asked six models to choose five sources from the same ten candidates on each of sixteen tasks. Withholding one candidate's longer excerpt, while keeping its title, web address, snippet and nine competitors unchanged, lowered its selection rate by 19.8 to 39.6 percentage points across the six models. Every 95\% confidence interval excluded zero. For the two models that wrote the briefs, unrelated text of the same length did not restore selection. Both chose the source more often when its competitors also lost their excerpts, as one would partly expect when five sources must be chosen. Giving both models the same excerpts increased the overlap between their selections from 56.3\% to 66.4\%. Institutions evaluating research systems can compare what the systems find through their own searches and what they choose when given the same source material.

\end{abstract}

\smallskip\noindent\textbf{Policy significance}\par
\noindent A public body commissioning a policy brief can ask a research system to show which sources it found and what text it retrieved from them. The distinction matters because a report can appear in a search result while little of its text reaches the model. In our experiment, all six models selected a source less often when only its title, web address and short passage were available while other sources came with longer excerpts. An agency comparing systems can give them the same documents to see how their choices differ. An institution publishing reports can check whether a system can find them and retrieve their text. Whether those reports support the brief's conclusions requires a separate assessment of the evidence.


\section{Introduction}

\begin{figure}[t]
\centering
\includegraphics[width=\textwidth]{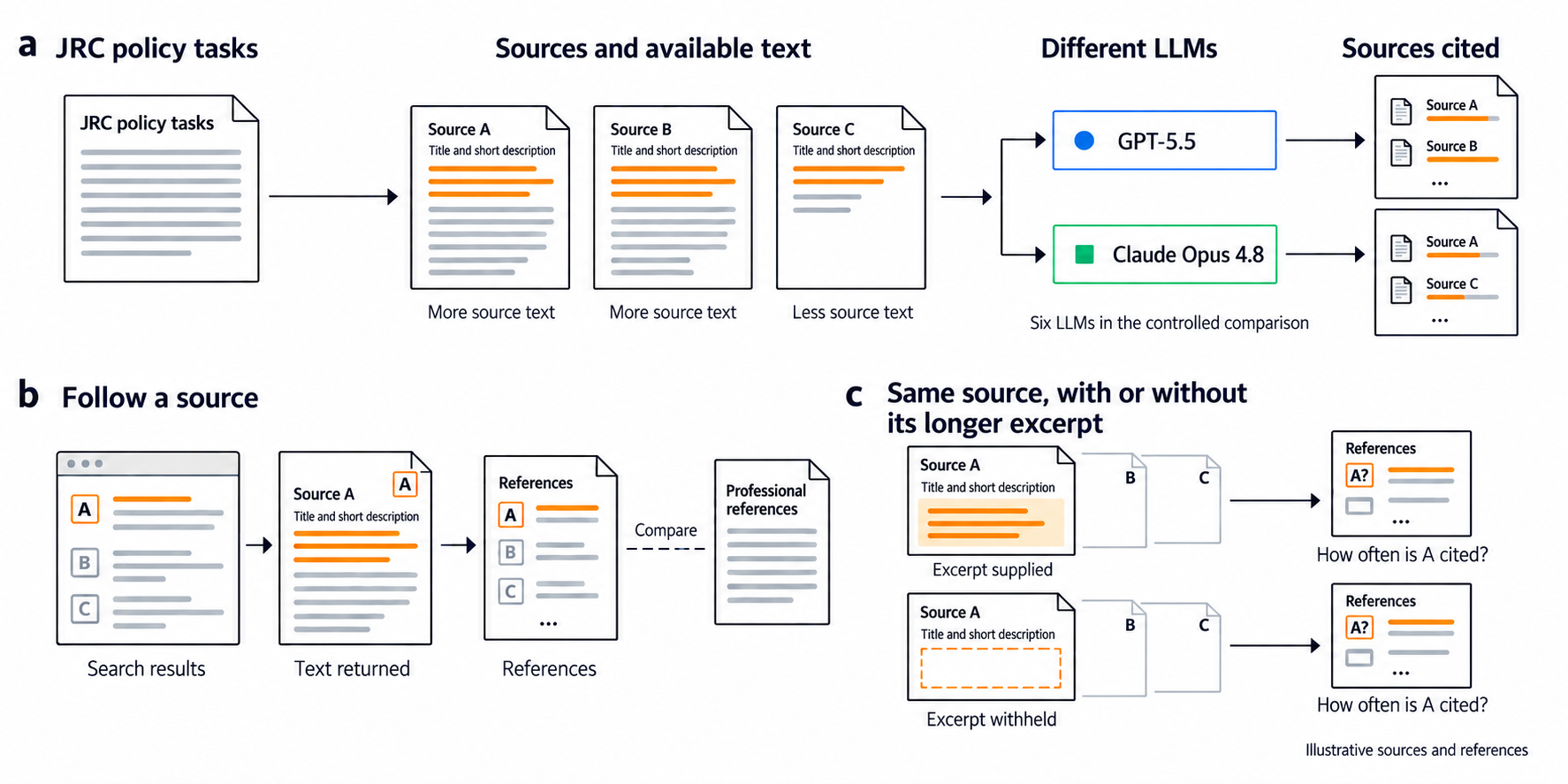}
\caption{\textbf{We trace what LLMs find and read, and test how the text that they can read changes what they cite.} \textbf{a}, GPT-5.5 (blue) and Claude Opus~4.8 (green) write briefs for JRC policy tasks and cite sources for which different amounts of text are available. \textbf{b}, In each brief we follow sources from the search results through returned text to the references, and we compare the references with those of professional documents. \textbf{c}, In the experiment, an LLM chooses among the same sources with and without the longer excerpt of one of them, the focal source. Its title, URL and snippet and the competing sources stay unchanged, and we measure how often the focal source is selected for the reference list. Six LLMs take part. The authors used OpenAI's image-generation tool in Codex on 30 September 2026 to draw this schematic from their description of the study. The example sources and reference lists are illustrative.}
\label{fig:concept}
\end{figure}

A policy analyst reading a brief may notice that a report they expected to see is missing. If a large language model (LLM) wrote the brief, its search tools may have missed the report, returned only a few lines of text, or retrieved the document before the model chose other sources. The bibliography alone cannot tell the analyst which of these happened. Public institutions are examining the use of generative AI for policy work \citep{jrc2025genai}. Evaluations of commercial research systems already consider report quality and citation accuracy \citep{du2025deepresearchbench,gou2025mind2web2,sharma2025researchrubrics}. We ask how the search and selection of sources shape the evidence that reaches the reader.

Using records from search-enabled models, \citet{strauss2025attribution} found that the pages a system visits and those it cites can differ. The records also vary in how much they reveal about each system's search. Such records cannot show whether a source goes uncited because the model could not read it. When a record contains no text for a source, the system may have decided against retrieving it, the attempt may have failed, or the retrieval may not have been disclosed. Models may also retrieve the sources that they already intend to cite. \citet{alkalbani2026review} changed access directly and report that enabling institutional library access increased the recovery of a 102-article literature-review corpus, which we read as evidence about the sources that a system discovers. Establishing whether missing text causes a source to be passed over among already identified candidates requires an experiment that fixes the candidates and varies only the available text. To our knowledge, no controlled study of source selection has varied whether one candidate's text is available while its title, URL and snippet and the competing candidates stay fixed.

We combine both kinds of evidence (Figure~\ref{fig:concept}). First, we trace 80 policy briefs written by GPT-5.5 and Claude Opus~4.8 on 20 tasks from the European Commission's Joint Research Centre (JRC). For every brief we record which sources appeared in the search results, which had their text returned and which were cited, and we compare the bibliographies with those of 20 professional documents written independently on the same tasks. Second, from the sources retrieved in these briefs we build a pool of ten candidate sources per task and ask six LLMs, including the two that wrote the briefs, to select five. We compare each LLM's selections when we supply one source's longer excerpt and when we withhold it. The source's title, URL and snippet, its position in the list and the nine competing sources stay the same.

The two systems find and cite different sources, and we could match only a small share of the professional references to each system's briefs. In the experiment, withholding a source's longer excerpt lowers its selection by 19.8 to 39.6 percentage points across the six LLMs. For the two models that wrote the briefs, unrelated text of the same length does not restore selection. Both select the source more often when the competing sources also lose their excerpts, as expected in part when five of the ten candidates must be selected. Giving the two models the same excerpts increases their agreement, although each agrees more often with a repeat of its own selection.

\section{Related work}

Researchers who adopt LLMs to draft manuscripts access and cite a wider range of prior work, including books and more recent, less cited papers \citep{kusumegi2025scientific}. Early language models fabricated a large share of their references \citep{walters2023fabrication}. Asked for references without search, current ones reproduce aspects of human citation practice while amplifying the preference for highly cited work \citep{algaba2024patterns,algaba2025deep}, which concentrates recognition in the way that the Matthew effect describes \citep{merton1968matthew,liu2025unequal}. Model-generated bibliographies can resemble human bibliographies in the connections among papers while differing in the topics the papers cover \citep{mobini2026structurally}, and researchers have also compared how people and models write about the work they cite, including when the model has access to web search \citep{liu2026citing}. LLM-based systems also synthesise scientific literature into cited answers \citep{skarlinski2024language,gottweis2025towards}.

A model first has to choose which sources to cite. Researchers who assess attribution ask whether the sources that it cites support what it says \citep{rashkin2023ais,gao2023alce}, and \citet{buchmann2026failure} separate failures in a response from failures to cite its supporting evidence. A document can support a claim even if it did not influence the answer \citep{wallat2025faithfulness,cohenwang2024contextcite}. Audits find unsupported citations \citep{liu2023verifiability,venkit2024search}, incorrect or nonexistent news references \citep{jazwinska2025citation}, and differences between the sources surfaced by generative and conventional search \citep{zhang2025coverage}. Search-trace studies describe source coverage and the relation between retrieval and final citations \citep{miroyan2026searcharena,strauss2025attribution}, and models from different providers cite different news outlets while concentrating on a small number of them \citep{yang2025news}.

Different search systems often return different sources for the same question. For the same queries, the sources retrieved by Google Search, AI Overviews and Gemini have pairwise Jaccard overlaps of 11\% to 18\%, against 46\% to 78\% between two runs of one system on a subsample of 100 queries \citep{grossman2026generative}, and repeated runs of an open-weight deep-research agent cite different sources \citep{zhai2026stochasticity}. The low overlap between the two systems in our briefs is in line with these results. We extend the comparison to the bibliographies of the briefs, follow each source from the search results through returned text to citation, and compare the bibliographies with professional references for the same tasks. In the experiment, we measure which candidates a model selects.

Experiments show that how a source is identified can affect whether a model chooses it. Changing a source label can shift a model's preference even when the texts convey the same meaning \citep{khan2026in}, removing or swapping outlet names changes citation patterns in political news synthesis \citep{dai2025media}, and author-name cues and candidate-pool composition affect reference selection \citep{he2025cited}. When eleven models from three providers select references from the same panels of papers, their choices concentrate on a subset of the papers. The choices of two models correlate at 0.77 to 0.83 within a provider and at 0.63 to 0.70 across providers, which the authors read as agreement that barely depends on the provider \citep{alemohammad2026cited}. In question-answering experiments, changes to the relevance of the evidence affect the position taken in the answer more than the stylistic edits tested \citep{wan2024evidence}, and random added documents can raise accuracy \citep{cuconasu2024noise}. \citet{walters2026retrieved} find that search-augmented models often answer from search snippets without opening the source pages.

Other experiments ask how editing a supplied page changes its visibility among competitors \citep{aggarwal2024geo} or which of two candidates is cited first \citep{vishwakarma2026cited}. Closest to our design, \citet{selvam2026citechoice} replay recorded search transcripts in which one document is rendered as structured text or as prose while the rest of the transcript stays fixed. Changing the format affects how many times the model cites the document. Its effect on whether the model cites the document at all remains uncertain (4.5 percentage points, 95\% confidence interval [\(-1.4\), 10.4]). These content interventions change how a candidate's text is written or presented, whereas we change whether it is available. We keep the candidates and the competing sources' text fixed, withhold one source's excerpt, and use off-topic text of equal length to test whether length alone explains the effect.

\section{Methods: tracing sources and testing source selection}

\begin{figure}[t]
\centering
\includegraphics[width=\textwidth]{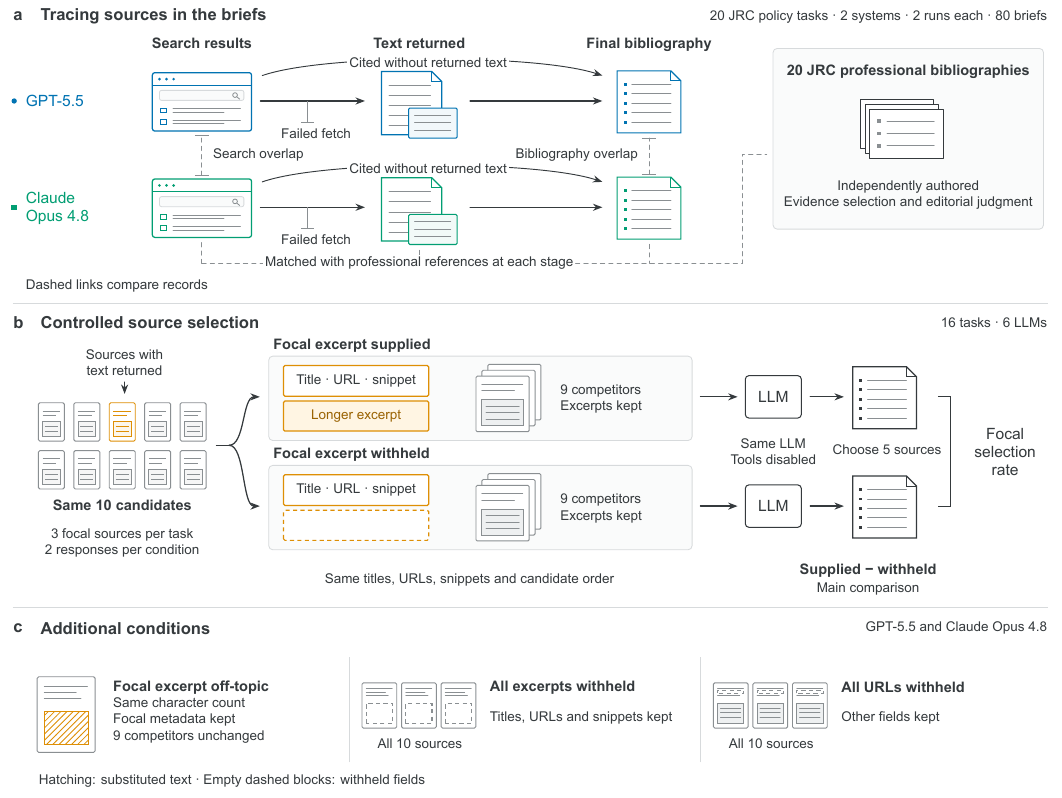}
\caption{\textbf{The study traces sources in LLM-written briefs and then varies the text of one candidate source in a controlled selection task.} \textbf{a}, GPT-5.5 (blue) and Claude Opus~4.8 (green) each write two briefs for 20 JRC policy tasks. For every source we record whether it appeared in the search results, whether its text was returned and whether it was cited. Dashed links mark the comparisons: search results and bibliographies between the two systems, and all three stages against the professional references. \textbf{b}, Each pool contains ten sources for which a run had text returned. Paired requests differ only in the longer excerpt of the focal source (amber), which is supplied or withheld. Its title, URL and snippet, the order of the candidates and the nine competitors' excerpts stay the same. The main comparison is the difference between the two conditions in how often the focal source is among the five selected. \textbf{c}, Additional conditions for GPT-5.5 and Claude Opus~4.8 replace the focal excerpt with off-topic text of the same length, withhold every excerpt, or withhold every URL.}
\label{fig:overview}
\end{figure}

\subsection{Briefs and professional documents}
\label{sec:records}

Each of the two models wrote 40 policy briefs. We used \texttt{gpt-5.5-2026-04-23} (GPT-5.5) and \texttt{claude-opus-4-8} (Claude Opus~4.8, hereafter Claude). Each model received the same writing instruction twice for each of 20 purposively selected JRC policy tasks. The instruction asked for a science-for-policy brief of approximately 1,000 words with 8--12 sources. We asked each model to rely on the sources it cited and to obtain the full text of any paper or report it used to support a claim (Appendix~\ref{sec:genericprompts}). We call each generation a \emph{run}.

The two models used different search tools, so we refer to a model together with its tools as a \emph{system}. GPT-5.5 used hosted web search, which discloses many result snippets per call without establishing which pages were read in full. Claude used separate search and fetch tools, with at most 25 uses of each, so its records show the text of each fetched page and each failed fetch. Both used medium reasoning effort and an output allowance of 128,000 tokens. We saved the complete responses, including every tool call and result in order.

For each task, one independently authored JRC policy publication is the \emph{professional document}, and its bibliography entries are the \emph{professional references}. The professional documents preceded the generated briefs by three to eleven months and contain two to twelve bibliography entries each (Appendix Table~\ref{tab:taskinventory}). The professional authors and editors chose these sources at a different time and under different instructions. Their bibliographies show what those teams chose and may omit other relevant evidence \citep{sahu2026rethinking}. The main reference lists of the 80 briefs, which we call their bibliographies, contain 686 entries (379 for GPT-5.5 and 307 for Claude), and the 20 professional documents contain 113 (Appendix~\ref{sec:corpus}).

\subsection{Tracing what each system found, read and cited}
\label{sec:observedmethods}

For every source in a run we record whether it appeared in a search result, whether a tool returned text from the source itself, and whether it is in the brief's main reference list (Figure~\ref{fig:overview}a; Appendix Table~\ref{tab:states}). We call these three states \emph{found}, \emph{text returned} and \emph{cited}. We also record failed attempts to fetch a source where the tool discloses them.

To compare the briefs with the professional documents, we check each of the 113 professional references against each of the four runs on its task. This gives 452 reference--run pairs, 226 per system. We counted a match only when the two entries identified the same resource. We used LLMs to review these matches. For 81 of the 452 pairs the review could not establish whether the brief cites the same resource, and we report how the results change if we count all of them as matches. For 19 of the 20 tasks, we checked search results for a possible match only when our screening procedure flagged one. We do not know how many matches this screen missed (Appendix~\ref{sec:identity}).

We measure how much two lists overlap by dividing the number of sources that they share by the number of distinct sources across both lists (Jaccard overlap). For example, if two lists of five share three sources, they overlap on three of their seven distinct sources. We use this measure for both search results and bibliographies. We identify sources by normalised URLs, DOIs and arXiv identifiers, which can miss the same document under two addresses. To see where differences in citation arise, we take the sources that one run cited from its own search results and the other run on the same task did not cite, and calculate the share that appeared in the other run's search results (Appendix~\ref{sec:sensitivities}).

\subsection{Selection experiment}
\label{sec:controlledmethods}

The experiment fixes the candidate sources and varies only the text supplied for one of them (Figure~\ref{fig:overview}b). For each task, we sample ten candidates from sources whose text a search tool returned in at least one run. We present each candidate with its title, its URL, a longer \emph{excerpt} of up to 8,000 characters taken from the source's text, and a \emph{snippet} that reproduces the first 500 characters of that excerpt. We reviewed where each excerpt starts and ends to reduce navigation text and other material that is not part of the document (Appendix~\ref{sec:selectiondesign}).

We call the candidate whose excerpt we vary the \emph{focal source}. In the \emph{supplied} condition all ten candidates have their excerpts. In the \emph{withheld} condition we remove the focal source's excerpt and nothing else changes: its title, URL, snippet and position in the list are the same, and so are the other nine candidates. With tools disabled, the model selects five of the ten candidates, mirroring the top-five source list requested in the writing instruction. The selection instruction states that excerpts can be partial (Appendix~\ref{sec:genericprompts}). Each task has three focal sources, and we present each in its own random order of the candidates. We send every input twice. Requests used medium reasoning effort and the providers' default sampling settings.

We use four randomly sampled tasks for development and the other sixteen for the main analysis, for a total of 96 planned responses per model in each of the two main conditions (16 tasks, three focal sources and two responses per input). The \emph{selection rate} is the share of these responses in which the focal source is among the five selected. The main comparison is the difference between the selection rates in the supplied and withheld conditions.

Six models take part: GPT-5.5 and Claude, which wrote the briefs, and GPT-5.4, GPT-5.4-mini, Claude Sonnet~4.6 and Claude Opus~5. For GPT-5.5 and Claude we add three conditions (Figure~\ref{fig:overview}c). In the \emph{off-topic} condition we replace the focal excerpt with text of the same length from a source on another task, which tests whether the amount of supplied text explains the effect. In the \emph{all-withheld} condition we remove every candidate's excerpt, so that the focal source is presented exactly as in the withheld condition and only its competitors change. In the \emph{no-URL} condition we remove every URL.

\subsection{Estimates and uncertainty}
\label{sec:estimation}

For the main estimates, each policy task carries the same weight. We first average the runs or responses for each task, then average across tasks. To calculate 95\% confidence intervals (CIs), we draw 10,000 bootstrap samples, each time resampling whole tasks so that responses to the same task stay together. We calculate estimates from unrounded values, so a reported difference can differ by 0.1 from the difference between two rounded rates. In the comparison of briefs, the intervals describe variation between tasks and do not cover errors in matching sources. In the experiment, a few responses listed six sources or failed, and we treat their outcomes as missing. We calculate the lowest and highest estimates consistent with the missing outcomes. For a selection rate, this means first treating every missing response as omitting the focal source, then treating every one as selecting it. We report both, together with a 95\% interval that runs from the 2.5th percentile of the lower estimate to the 97.5th percentile of the upper one (Appendix~\ref{sec:selectiondesign}).

\section{Results}
\label{sec:results}

\subsection{The systems find and cite different sources}
\label{sec:overlap}

\begin{figure}[t]
\centering
\includegraphics[width=\textwidth]{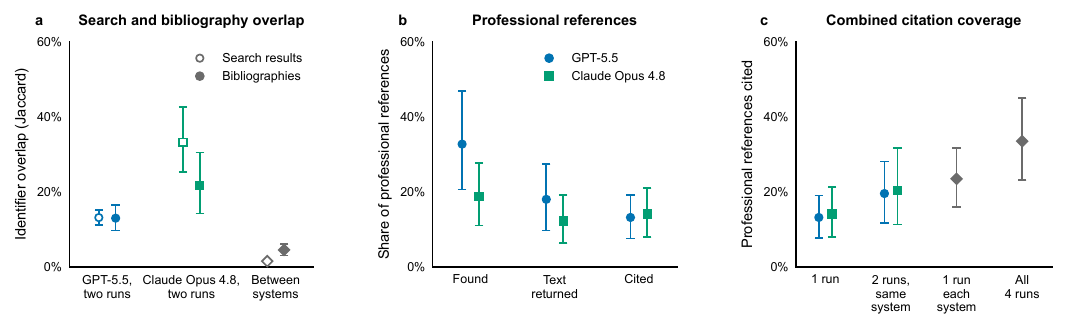}
\caption{\textbf{The two systems find and cite different sources, and each cites few of the professional references.} Twenty JRC policy tasks, two runs per system. Tasks are weighted equally, and whiskers are 95\% CIs from 10,000 bootstrap resamples of tasks. \textbf{a}, Jaccard overlap of the sources in the search results (hollow markers) and in the bibliographies (filled markers), between two runs of the same system and between a GPT-5.5 run and a Claude Opus~4.8 run on the same task. \textbf{b}, Share of the 226 reference--run pairs per system in which the professional reference was found in the search results, had its text returned, and was cited. \textbf{c}, Share of professional references cited by at least one run when runs are combined. Panels b and c count matches confirmed in LLM-assisted review and do not include unresolved or missed matches.}
\label{fig:sourcehistory}
\end{figure}

Figure~\ref{fig:sourcehistory}a shows that, given the same task, the two systems rarely find or cite the same sources. The bibliographies of a GPT-5.5 brief and a Claude brief overlap by 4.6\% (95\% CI [3.1, 6.1]), compared with 21.8\% between two Claude briefs and 13.1\% between two GPT-5.5 briefs. The search results of GPT-5.5 and Claude overlap by 1.6\% ([1.3, 1.9]). When one system cited a source from its own search results and the other did not cite it, the source had usually not appeared in the other system's disclosed search results either. Of such sources cited by Claude, 14.4\% appear in GPT-5.5's search results ([10.2, 19.0]). Of those cited by GPT-5.5, 5.6\% appear in Claude's ([3.3, 8.0]). These shares are higher when we compare two runs of the same system (Appendix~\ref{sec:sensitivities}). The logs confirm when a source appeared. A missing entry leaves open whether the system saw it.

Neither system cites many of the professional references (Figure~\ref{fig:sourcehistory}b). In a run, GPT-5.5's search results contain 32.8\% of the task's professional references (95\% CI [20.7, 46.9]) and Claude's contain 18.9\% ([11.1, 27.8]). Text from the reference itself is returned for 18.1\% ([9.8, 27.5]) in GPT-5.5's runs and for 12.3\% ([6.4, 19.3]) in Claude's. GPT-5.5's briefs cite 13.3\% ([7.7, 19.2]) and Claude's cite 14.2\% ([8.0, 21.1]). These shares count confirmed matches. If all 81 unresolved pairs were matches, the cited shares would be 35.4\% for GPT-5.5 and 26.6\% for Claude. The four runs on a task together cite 33.6\% of its professional references ([23.2, 45.1]; Figure~\ref{fig:sourcehistory}c), so the runs only partly recover the same references. The cited shares remain low when we restrict the comparison to recent professional references (Appendix Table~\ref{tab:recency}).

Appendix Figure~\ref{fig:access} shows that the models cite a larger share of sources whose text was returned than of all sources in their search results. GPT-5.5 cites 44.0\% of the sources whose text was returned (95\% CI [40.2, 47.6]) and Claude cites 67.1\% ([59.1, 74.8]). By comparison, GPT-5.5 cites 4.2\% and Claude cites 18.9\% of all the sources that appeared in their search results. This association does not show that reading a source makes a system cite it. A system may fetch the sources that it already intends to cite, and a fetch can fail. The systems also cite sources whose text was not returned. The logs show no text from the source for 15.3\% of GPT-5.5's references (95\% CI [10.8, 20.0]) and 31.0\% of Claude's ([21.9, 40.8]), although the tools may not disclose every retrieval (Appendix~\ref{sec:accessinventory}). The experiment therefore fixes the candidates and varies the text.

\subsection{Withholding a source's excerpt lowers its selection in all six models}
\label{sec:experiment}

\begin{figure}[t]
\centering
\includegraphics[width=\textwidth]{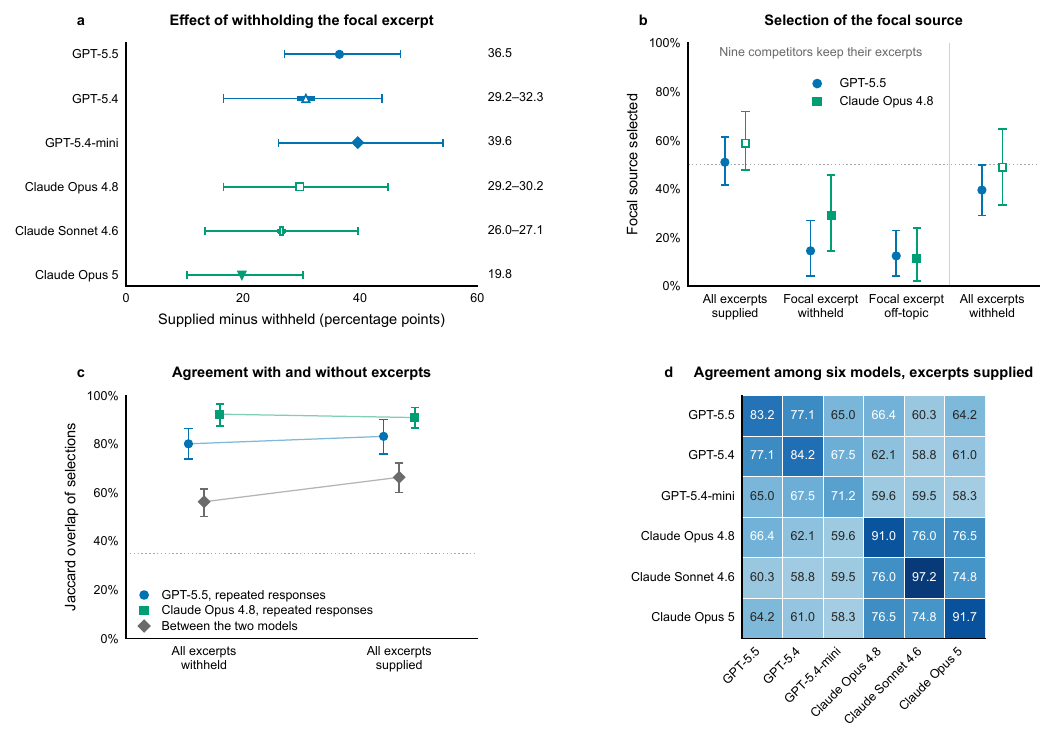}
\caption{\textbf{Withholding a source's excerpt lowers its selection, the loss depends on the competitors' text, and models still choose differently from the same candidates.} Sixteen tasks; each model selects five of ten candidates. Tasks are weighted equally, and whiskers are 95\% CIs from 10,000 bootstrap resamples of tasks. Where responses are missing, a thick segment shows the range between counting them as not selected and as selected, a hollow marker shows its midpoint, and whiskers show the 95\% interval that covers both. \textbf{a}, Difference in the selection rate of the focal source between the supplied and withheld conditions, for six models. Labels give the difference, or its range where responses are missing. \textbf{b}, Selection rate of the focal source for GPT-5.5 and Claude Opus~4.8 when all excerpts are supplied, when the focal excerpt is withheld or replaced by off-topic text of the same length while the nine competitors keep their excerpts, and when all ten excerpts are withheld. The dotted line marks the rate expected if five of the ten candidates were selected uniformly at random. \textbf{c}, Jaccard overlap between two responses of the same model and between the two models, with all excerpts withheld and with all supplied. The dotted line marks the expected overlap of two independent random selections (35.0\%). \textbf{d}, Jaccard overlap (\%) with all excerpts supplied for the six models. Diagonal cells compare two responses of one model, and the other cells compare two models.}
\label{fig:selection}
\end{figure}

In the experiment the models have no search tools and choose among the same ten candidates. Figure~\ref{fig:selection}a shows that the focal source is selected less often when its own excerpt is withheld and its nine competitors keep theirs. GPT-5.5 selects the focal source in 51.0\% of responses when the excerpt is supplied and in 14.6\% when it is withheld, a reduction of 36.5 percentage points (95\% CI [27.1, 46.9]). For Claude the reduction is 29.2 to 30.2 points (95\% interval [16.7, 44.8]). The range arises because one response listed six sources, and we count its outcome both as not selected and as selected. The other four models also select the source less often when its excerpt is missing. Across the six models the reduction ranges from 19.8 to 39.6 points, and every interval excludes zero (Appendix Table~\ref{tab:variants}).

The reduction is consistent across tasks. GPT-5.5's selection rate falls in fifteen of the sixteen tasks and is unchanged in one. Claude's rate falls in ten or eleven of the sixteen tasks, depending on how we count the six-source response, and never rises (Appendix Figure~\ref{fig:selectionadditional}a). Each model's estimate changes by less than three points when we include all twenty tasks, and the reduction appears whether the focal source is in the first or the second half of the candidate list (Appendix~\ref{sec:selectiondesign}).

Could the amount of text alone explain the effect? We tested this for the two models that wrote the briefs. When we replace the focal excerpt with text of the same length from an unrelated source, GPT-5.5 selects the focal source in 12.5\% of responses and Claude in 11.5\%, no more often than when the excerpt is withheld (Figure~\ref{fig:selection}b). For Claude, off-topic text lowers selection by a further 17.7 points relative to withholding (95\% CI [6.3, 31.3]). For GPT-5.5 the 2.1-point reduction is not distinguishable from zero ([\(-2.1\), 7.3]). The control does not separate the relevance of the excerpt from its consistency with the source's title and snippet (Appendix~\ref{sec:extensions}).

\subsection{A source is more likely to be selected when its competitors also lose their excerpts}
\label{sec:relative}

Both models choose the focal source more often when the other nine candidates also lose their excerpts (Figure~\ref{fig:selection}b). In the all-withheld condition the focal source is presented exactly as in the withheld condition, with its title, URL and snippet, and only the competitors' excerpts are removed. GPT-5.5 then selects the focal source in 39.6\% of responses, 25.0 points more than when it alone lacks an excerpt (95\% CI [14.6, 35.4]). For Claude the increase is 18.8 to 20.8 points (95\% interval [6.3, 36.5]).

Part of this recovery follows from the design. Five of the ten candidates must be selected, so when all candidates are presented in the same way, with or without excerpts, a randomly sampled focal source is selected half of the time on average. In this comparison, what puts a source at a disadvantage is that its competitors offer more to read. Between the two matched conditions, all excerpts supplied and all withheld, GPT-5.5 selects the focal source 11.5 points more often with excerpts supplied ([2.1, 21.9]), and Claude selects it 8.3 to 11.5 points more often, with an interval that includes zero ([\(-4.2\), 22.9]; Appendix~\ref{sec:extensions}).

\subsection{Models choose differently from the same candidates}
\label{sec:agreement}

Giving two models the same candidates and the same text does not make them select the same sources (Figure~\ref{fig:selection}c). With every excerpt supplied, the selections of GPT-5.5 and Claude have a Jaccard overlap of 66.4\% (95\% CI [60.1, 72.4]). Two responses of one model to the same input overlap more, 83.2\% for GPT-5.5 ([76.0, 90.2]) and 91.0\% for Claude ([86.8, 95.1]). Supplying the excerpts brings the two models closer. Their overlap is 56.3\% in the all-withheld condition and 66.4\% with every excerpt supplied, a paired difference of 10.1 points ([3.2, 17.2]), while each model's agreement with itself is high in both conditions. Among the five models other than GPT-5.4-mini, two models of the same family (GPT or Claude) agree more (74.8\% to 77.1\%) than two models of different families (58.8\% to 66.4\%; Figure~\ref{fig:selection}d). GPT-5.4-mini's two responses to the same input agree less than those of the other models (71.2\%). These overlaps compare selections from a common list of ten candidates and are not comparable with the overlaps between bibliographies in Section~\ref{sec:overlap}.

Fifteen candidates across ten tasks also appear in the professionals' bibliographies. Claude selects these candidates more often than others in the same pools (Appendix~\ref{sec:professional}). With every excerpt supplied, Claude selects them at a rate of 84.4\%, against 44.0\% for the other candidates in the same tasks, a difference of 40.5 points (95\% CI [15.0, 56.9]). For GPT-5.5 the difference is 18.9 points, with an interval that includes zero ([\(-10.2\), 43.5]). Claude's preference persists when every excerpt or every URL is withheld, and the $p$-values of its three differences remain below 0.05 after Holm adjustment for the six comparisons (Appendix Table~\ref{tab:professional}). We also added thirteen professionally cited sources to the pools for nine tasks. Both models chose them about as often as the other candidates, although the intervals are wide enough to allow a preference in either direction. Supplying their excerpts raises their selection by 9.9 points for GPT-5.5 ([1.9, 19.1]) and by 10.8 points for Claude, with an interval that includes zero ([\(-5.9\), 32.4]; Appendix Figure~\ref{fig:addedsources}).

The models also differ in the types of sources they choose. Eleven tasks include both academic sources and sources from EU institutions. GPT-5.5 selects academic sources 20.6 points less often than EU sources ([4.1, 37.1]). Claude selects academic sources 12.6 points more often, although its interval includes zero ([\(-11.8\), 36.7]). The paired difference between the two models is 33.2 points ([13.7, 53.9]; Appendix~\ref{sec:sourcetypes}).

\FloatBarrier

\section{Discussion and conclusion}

What an LLM cites depends on what it finds and on what it can read. In the briefs, two systems given the same task found and cited largely different sources, and each cited few of the references that professionals had chosen.

In the experiment, the same source was selected far less often when the model could read only its title and snippet while the competing sources came with longer excerpts. Text of equal length from an unrelated source did not restore selection and, for Claude, lowered it further, so length alone does not explain the effect. A longer excerpt can make a source's relevance easier to assess, and the choice depends on what is supplied for the competing candidates. When no candidate had an excerpt, the same source regained much of its lost selection.

The models agreed more often when both could read the excerpts. Even then, each model's choices were closer to its own choices on a second attempt than to the other model's. Among the five models other than GPT-5.4-mini, those in the same family also agreed more often. Claude continued to favour the small set of candidates that professionals had cited even when we removed the excerpts or the web addresses. Titles and snippets still offered clues to both the subject and the publisher, so we cannot tell which clues Claude used.

A public institution that publishes a report may want researchers using LLMs to be able to find it and read its text. Automated access to web content is becoming more restricted \citep{longpre2024consent,zhao2026publishers,fayolle2026llmbot}. Enabling institutional library access increased the recovery of a literature-review corpus in an earlier study \citep{alkalbani2026review}. Here we find that access also matters after the search has found the source. A publisher can check whether a report appears in a system's search results and whether the system can retrieve the report's text. A team commissioning a brief can supply documents that it wants the system to consider. We examined this possibility on four tasks for which we had saved the text of ten professional references, including three JRC reports. We attached each task's references to Claude's writing instructions. Across two briefs per task, Claude cited the attached references in 17 of 20 cases, compared with 3 of 20 in the earlier briefs without attachments (Appendix~\ref{sec:attached}). Attaching a reference supplied its identity and text and signalled that the commissioning institution had chosen it. Any of these changes could have contributed to the difference.

An institution choosing between research systems can give both the same policy question and compare the sources that their searches find. It can then give the models the same candidate documents and excerpts to see where their choices still differ. The first comparison evaluates each model together with its search tools. The second isolates differences in selection under common conditions. A team that needs to judge the advice in a finished brief must also examine whether the cited documents support its claims and whether it overlooks evidence that would change its conclusions. Those questions remain open in our study.

\paragraph{Limitations}
\label{sec:limitations}
The 20 JRC tasks were selected for this study, and their descriptions are restricted. The additional briefs and sources tell us more about these tasks, but they cannot establish how common these patterns are across policy domains. In the briefs we also observe each model together with its own search tools, and providers differ in how much they disclose.

The comparison with professional references has two further limits. We used LLMs to match sources without independent human validation. We could not resolve 18\% of reference--run pairs, we do not know how many search matches our screening missed, and the confidence intervals do not account for matching errors. The professional teams also wrote at different times and under different instructions. We have no second professional team for the same task against which to judge how much disagreement to expect.

The experiment asks models to choose five of ten sources that a search tool had already retrieved. Even when we withheld a longer excerpt, the model could still read a 500-character snippet. We did not test a condition with only an abstract, and the comparisons involving shorter excerpts cover five tasks. The quota partly explains why a source recovers when its competitors also lose their excerpts. The experiment cannot tell us how much of the disagreement between finished briefs arises from access to text. We report confidence intervals without a multiple-comparison adjustment and apply a Holm adjustment to the six tests involving professionally cited candidates. We tested attachments with one system on the four tasks for which we had saved usable text for the largest number of professional references. The briefs without attachments were generated separately.

\clearpage

\section*{Funding statement}
This research was supported by funding from the European Commission's Joint Research Centre (JRC), the Vrije Universiteit Brussel Research Council (VUB-OZR), and the Flemish Government under the ``Onderzoeksprogramma Artifici\"ele Intelligentie (AI) Vlaanderen'' programme. The JRC set the policy tasks, supplied the professional documents and cleared the manuscript for submission.
Andres Algaba acknowledges support from the Francqui Foundation (Belgium) through a Francqui Start-Up Grant and a fellowship from the Research Foundation Flanders (FWO) under Grant No.~1286924N.
Vincent Ginis acknowledges support from Research Foundation Flanders under Grant No.~G032822N and G0K9322N.

\section*{Competing interests}
Ines Costa Carrapico is affiliated with the European Commission's Joint Research Centre, which funded this research. The authors declare no additional competing interests.

\section*{Author contributions}
Andres Algaba and Brecht Verbeken implemented the code and performed the analyses.
All authors conceived the study, verified the experiments and contributed to the writing.

\section*{Ethics statement}
The 20 professional documents are policy publications supplied by the JRC for this comparison, and only their bibliographies are analysed. The generated briefs were produced by commercial systems under their terms of service on policy tasks the JRC defined. The web pages and documents whose text appears in the saved records were retrieved by those systems in the course of the recorded runs, and the study reuses that saved text, without further crawling, in the selection experiment and in the attachments of Appendix~\ref{sec:attached}. Excerpts of third-party text were supplied to the models only as experimental inputs and are not redistributed. The only personal data processed were the author names in bibliographic entries. The study does not evaluate the professional authors, whose bibliographies are treated as records of editorial choice and not as a standard. The review of source identities, the cross-check of source types and the reading of the reference lists in Appendix~\ref{sec:attached} were performed with LLM assistance and are labelled as such wherever they enter a result.

\section*{Data availability statement}
The analysis code is available on GitHub (\url{https://github.com/AndresAlgaba/llms_cite_and_read}, commit \href{https://github.com/AndresAlgaba/llms_cite_and_read/tree/41a50570be6d041bcb05a97369537a11b6e46d8b}{\texttt{41a5057}}), and the numerical data are on Zenodo (\url{https://doi.org/10.5281/zenodo.24842714}). Appendix~\ref{sec:genericprompts} gives the generic prompts. Access to the original task descriptions and professional documents requires JRC authorisation. We do not distribute raw search records, model responses or third-party source text because they contain restricted task information or material that we cannot redistribute.

The briefs and selections were obtained through the OpenAI API from \texttt{gpt-5.5-2026-04-23}, \texttt{gpt-5.4-2026-03-05} and \texttt{gpt-5.4-mini-2026-03-17}, and through the Anthropic API from \texttt{claude-opus-4-8}, \texttt{claude-sonnet-4-6} and \texttt{claude-opus-5}.

The analysis environment uses Python 3.11.17 with \textit{NumPy 2.4.6}, \textit{pandas 3.0.3}, \textit{SciPy 1.17.1}, \textit{matplotlib 3.11.0}, \textit{seaborn 0.13.2}, \textit{httpx 0.28.1}, \textit{playwright 1.61.0}, \textit{pypdf 6.21.1}, and \textit{openpyxl 3.1.5}.

\clearpage
\bibliographystyle{unsrtnat}
\bibliography{references}

\clearpage
\appendix
\makeatletter
\@addtoreset{equation}{section}
\makeatother
\renewcommand{\theequation}{\arabic{equation}}
\renewcommand{\theHequation}{app.\thesection.\arabic{equation}}

\setcounter{figure}{0}
\renewcommand{\thefigure}{A\arabic{figure}}
\renewcommand{\theHfigure}{A.\arabic{figure}}
\setcounter{table}{0}
\renewcommand{\thetable}{A\arabic{table}}
\renewcommand{\theHtable}{A.\arabic{table}}
\section{Appendix}

\subsection{Tasks, briefs and reference lists}
\label{sec:corpus}

Each task asked for a science-for-policy brief of approximately 1,000 words for a senior EU policymaker, with an evidence annex. The common instruction prioritised EU evidence and the preceding five years (Appendix~\ref{sec:genericprompts}). Table~\ref{tab:taskinventory} lists, for each task, the time between the professional document and the generated briefs and the size and age of the professional bibliography. The topics, policy areas and document contents are restricted, so the table describes the composition of the corpus without establishing the breadth of policy domains.

We checked every reference list in the 80 briefs and the 20 professional documents against the saved records. The briefs contain 686 entries in their main reference lists. The analysis uses these lists as written, including lists that depart from the requested number of sources or format, and does not use the evidence annexes. In the professional documents, removing one confirmed duplicate leaves 113 bibliography entries. We exclude figure attributions and footer links, and one entry groups two legal documents. These are counts of bibliography entries and not of unique documents.

\begin{table}[H]
\centering
\caption{\textbf{The 20 tasks differ in the time between the professional document and the briefs and in the size of the professional bibliography.} The lag is the number of calendar months between the publication of the professional document and the generation of the briefs. The year classes use the years declared in the bibliography entries. The 2021 column contains entries dated 2021 without month and day.}
\label{tab:taskinventory}
\small
\begin{adjustbox}{max width=\textwidth}
\begin{tabular}{l r r rrrr}
\toprule
Task & Lag (months) & Entries & 2022--2026 & 2021 & $\leq2020$ & Undated \\
\midrule
T01 & 11 & 3 & 3 & 0 & 0 & 0 \\
T02 & 11 & 2 & 1 & 1 & 0 & 0 \\
T03 & 10 & 6 & 6 & 0 & 0 & 0 \\
T04 & 11 & 2 & 2 & 0 & 0 & 0 \\
T05 & 3 & 2 & 2 & 0 & 0 & 0 \\
T06 & 11 & 4 & 4 & 0 & 0 & 0 \\
T07 & 11 & 6 & 4 & 0 & 2 & 0 \\
T08 & 9 & 6 & 5 & 0 & 1 & 0 \\
T09 & 9 & 5 & 4 & 0 & 1 & 0 \\
T10 & 9 & 5 & 2 & 0 & 2 & 1 \\
T11 & 9 & 8 & 8 & 0 & 0 & 0 \\
T12 & 9 & 8 & 5 & 0 & 0 & 3 \\
T13 & 9 & 12 & 8 & 1 & 3 & 0 \\
T14 & 9 & 2 & 2 & 0 & 0 & 0 \\
T15 & 5 & 5 & 3 & 0 & 1 & 1 \\
T16 & 6 & 5 & 5 & 0 & 0 & 0 \\
T17 & 7 & 10 & 2 & 0 & 8 & 0 \\
T18 & 8 & 8 & 7 & 0 & 1 & 0 \\
T19 & 6 & 7 & 7 & 0 & 0 & 0 \\
T20 & 6 & 7 & 6 & 0 & 0 & 1 \\
\midrule
Total & & 113 & 86 & 2 & 19 & 6 \\
\bottomrule
\end{tabular}
\end{adjustbox}
\end{table}

\subsection{Source identity and matching}
\label{sec:identity}

Within each run, we identify a source by its normalised URL, its DOI or its version-specific arXiv identifier. A domain alone does not identify a document. We checked the identifiers extracted from each brief against the brief itself. Appearing in a search result, being linked from another page, being requested and having text returned are recorded separately, and a link inside a returned page does not count as returned text for the linked source. The order of events follows the order of the saved tool calls and results. Table~\ref{tab:states} defines the recorded states.

To match professional references to sources in a run, we used hyperlinks in the professional documents, searched the saved results for candidate matches and examined records with different identifiers that might refer to the same source. On 7 September 2026, GPT-5.5 proposed matches for 704 cases covering 4,355 pairs of records from 19 tasks. Claude Opus~4.8 gave a second judgment on 141 of those cases. Two OpenAI Codex reviewers divided the 4,355 pairs between them and checked each pair against the saved evidence. On 11 September 2026, two reviewers using Codex separately checked all 2,526 pairs for the remaining task. Across the 20 tasks, we reviewed 6,881 distinct pairs. We did not independently validate the matches by human review.

For each professional reference, we asked whether the brief cited the same source. We counted a match if at least one entry identified it. If we could rule out every entry, we recorded a non-match. We marked the remaining cases as unresolved. Of the 452 reference--run pairs, 50 are confirmed matches, 321 are confirmed non-matches and 81 are unresolved (55 for GPT-5.5 and 26 for Claude). A match at the search stage requires a search-result record in the same run. For 19 tasks, the search results were compared only where a screening step proposed a candidate, which it did for 156 reference--run pairs. For the remaining task, all search results were compared (24 pairs). We could not estimate how many genuine matches the screening step overlooked.

\begin{table}[H]
\centering
\caption{\textbf{What is recorded for each source.} Each state is recorded within a run, except the professional reference. A source can be in several states, and the states need not occur in sequence.}
\label{tab:states}
\small
\begin{adjustbox}{max width=\textwidth}
\begin{tabular}{L{0.16\textwidth} L{0.37\textwidth} L{0.38\textwidth}}
\toprule
State & Recorded evidence & Limit of interpretation \\
\midrule
Professional reference & Bibliography entry in the task's professional document & An observed editorial choice, not required evidence \\
\addlinespace
Found & A returned search result identifies the source & The title or snippet may be all that is visible \\
\addlinespace
Text returned & A tool result linked to the source contains its text or an encoded document & The amount and form are recorded; reading in full is not assumed \\
\addlinespace
Failed fetch & A request for the source returns an explicit failure & A later request or another route may succeed \\
\addlinespace
Cited & Entry in the main reference list of the brief & Citation does not establish that the source supports a claim or was relied on \\
\bottomrule
\end{tabular}
\end{adjustbox}
\end{table}

\subsection{Sensitivity of the comparisons between briefs and with professional references}
\label{sec:sensitivities}

\subsubsection{Definition of a match}
Under the main definition a match requires the same resource. GPT-5.5's search results then contain a confirmed match for 56 of its 226 reference--run pairs and Claude's for 32 of 226, which gives shares of 32.8\% (95\% CI [20.7, 46.9]) and 18.9\% ([11.1, 27.8]) when tasks are weighted equally. The difference is 14.0 points ([6.2, 22.4]). The cited shares of GPT-5.5 and Claude differ by \(-0.9\) points ([\(-9.4\), 7.0]). Under a broader definition that also accepts another version of the same work without verifying it, the shares found in the search results rise to 34.9\% for GPT-5.5 and 22.7\% for Claude, and the cited shares to 17.5\% and 16.2\%. The difference between the cited shares remains indistinguishable from zero (+1.4 points [\(-7.3\), 9.5]).

\subsubsection{Where the two systems' citations diverge}
For each ordered pair of runs on a task, we take the sources that the first run cited from its own search results and the second run did not cite, and calculate the share that appeared in the second run's search results. For sources cited by Claude and not by GPT-5.5 the share is 14.4\% (95\% CI [10.2, 19.0]), and in the other direction it is 5.6\% ([3.3, 8.0]), averaging the four pairings of a Claude run with a GPT-5.5 run within each task. Between two runs of the same system the shares are higher, 37.8\% for Claude ([27.7, 48.6]) and 23.1\% for GPT-5.5 ([17.2, 29.3]). We compare sources by identifier and the tools disclose search results differently, which limits what the unrecorded share can show.

\subsubsection{Combining runs}
A professional reference is covered by a set of runs when at least one of them cites it. Two Claude runs cover 20.5\% of the professional references (95\% CI [11.4, 31.8]) and two GPT-5.5 runs cover 19.6\% ([11.8, 28.2]). One run of each system covers 23.6\% ([16.1, 31.7]), averaged over the four such combinations per task, and all four runs cover 33.6\% ([23.2, 45.1]). Combining the two systems does not cover clearly more than two runs of one system: the gains are 3.1 points over two Claude runs ([\(-5.5\), 11.0]) and 3.9 points over two GPT-5.5 runs ([\(-2.6\), 11.3]). In pooled counts, at least one run cites 30 of the 113 professional references, and at least one run finds 42 of them in its search results.

\subsubsection{Timing and recency}
The professional documents were published three to eleven months before the briefs were generated. The writing instruction prioritised the preceding five years, allowed older seminal work when justified, and set no cutoff tied to the professional publication. By the years declared in the generated entries, 13.4\% of Claude's and 11.6\% of GPT-5.5's entries are later than the year of the professional document. We did not verify the dates independently, and these shares do not quantify how much of the non-overlap is due to timing.

Of the 113 professional references, 86 have declared years 2022--2026, 19 have years 2020 or earlier, two have a 2021 date without month and day, which straddles the five-year boundary, and six are undated. Table~\ref{tab:recency} repeats the comparison for the recent references on the same 20 tasks. We did not judge whether each older reference qualifies as seminal work, so the restricted comparisons show sensitivity to recency only. Among the 86 recent references, with 172 reference--run pairs per system, GPT-5.5 has 23 confirmed citations and 40 unresolved pairs, and Claude has 21 and 17.

\begin{table}[H]
\centering
\caption{\textbf{Few professional references are cited even when the comparison is restricted to recent ones.} Shares (\%) of professional references found in the search results and cited, with 95\% CIs in brackets (10,000 bootstrap resamples of tasks). Runs are averaged within task and tasks are weighted equally. Each reference is compared with two runs per system. The intervals describe variation between tasks and do not include uncertainty in matching or in the declared years.}
\label{tab:recency}
\small
\begin{adjustbox}{max width=\textwidth}
\begin{tabular}{L{3.6cm} r rr rr}
\toprule
 & & \multicolumn{2}{c}{GPT-5.5} & \multicolumn{2}{c}{Claude Opus~4.8} \\
\cmidrule(lr){3-4}\cmidrule(lr){5-6}
Professional references & $n$ & Found & Cited & Found & Cited \\
\midrule
All & 113 & 32.8 [20.7, 46.9] & 13.3 [7.7, 19.2] & 18.9 [11.1, 27.8] & 14.2 [8.0, 21.1] \\
Declared 2022--2026 & 86 & 37.1 [23.9, 51.4] & 15.6 [9.0, 22.6] & 21.6 [13.8, 30.5] & 14.9 [8.3, 22.0] \\
Declared 2021--2026 or undated & 94 & 34.5 [21.6, 49.2] & 13.9 [8.1, 20.0] & 20.6 [13.1, 29.4] & 14.1 [7.7, 21.1] \\
\bottomrule
\end{tabular}
\end{adjustbox}
\end{table}

\subsubsection{Unresolved matches}
If we take the confirmed matches and non-matches as given, the 81 unresolved pairs bound the cited share between 13.3\% and 35.4\% for GPT-5.5 and between 14.2\% and 26.6\% for Claude. The difference between GPT-5.5 and Claude then lies between \(-13.3\) and \(+21.2\) percentage points. These bounds treat every unresolved pair separately, come before sampling uncertainty and do not cover errors in the confirmed labels.

\subsection{Returned text, failed fetches and citations without a recorded route}
\label{sec:accessinventory}

Across the 80 runs the records identify 11,563 sources, counting a source once per run. Of these, 7,204 appear in GPT-5.5's search results and 1,563 in Claude's. GPT-5.5's count is larger because its hosted search discloses many results per call. The records show the identifiers that each tool disclosed and not the documents that a model considered.

\begin{figure}[tb]
\centering
\includegraphics[width=\textwidth]{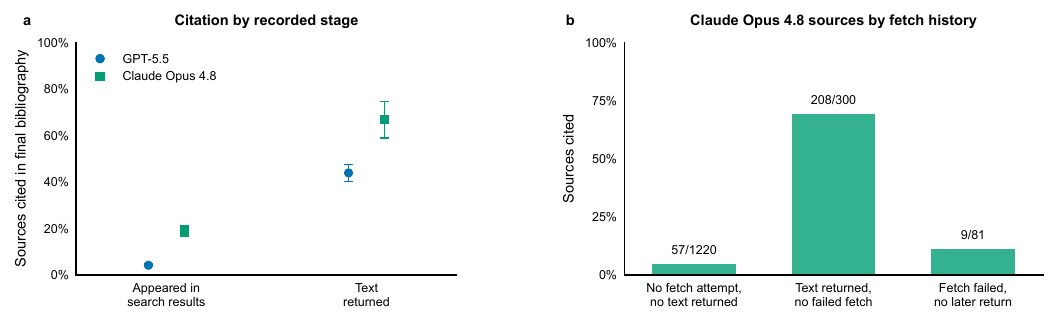}
\caption{\textbf{The models cite a larger share of sources whose text was returned than of all sources in their search results.} \textbf{a}, Share of sources cited in the final bibliography among all sources in the search results and among sources whose own text was returned, averaged within task and then over the 20 tasks. Whiskers are 95\% CIs from bootstrap resampling of tasks. Most sources with returned text also appeared in the search results, so the two groups overlap, and the comparison does not separate what a system chose to fetch from what it could access. \textbf{b}, Claude Opus~4.8 sources by fetch history, pooled over runs. Labels give the cited sources over all sources in the group. Two small groups are not shown: one source with a fetch attempt and no returned text, and three sources fetched successfully after a failed fetch. All four were cited.}
\label{fig:access}
\end{figure}

Text was returned for 745 sources in GPT-5.5's runs and for 303 in Claude's, of which 320 and 211 are cited. Weighting tasks equally, the cited shares are 44.0\% for GPT-5.5 (95\% CI [40.2, 47.6]) and 67.1\% for Claude ([59.1, 74.8]), against 4.2\% ([3.8, 4.8]) and 18.9\% ([16.9, 21.2]) of all sources in the search results (Figure~\ref{fig:access}a). Most sources with returned text had also appeared in the search results, so the two groups overlap. The comparison does not separate a system's choice of what to fetch from failures of access. A system may fetch the sources that it already intends to use, and the writing instruction required full-text access for claims supported by papers and reports.

Claude's records show 402 attempts to fetch a page. Of the 97 that failed, 71 failed because the page was inaccessible or disallowed, 17 because the requested URL was absent from the model's context, seven because of rate limits and two because the service was unavailable. At least one fetch failed in 35 of Claude's 40 runs. GPT-5.5's records contain 477 requests to open a page or to find text in it and disclose no failures, so the failure rates of the two systems cannot be compared. Of the 84 sources for which a Claude fetch failed, three were fetched successfully later, and all three were cited. Nine of the other 81 were cited without returned text (Figure~\ref{fig:access}b).

Counting references instead of sources, text was returned for 320 of GPT-5.5's 379 references and for 210 of Claude's 307, where two recorded sources correspond to one Claude reference. Weighting tasks equally, these are 84.7\% (95\% CI [80.0, 89.2]) and 69.0\% ([59.2, 78.1]) of the references, which leaves 15.3\% ([10.8, 20.0]) and 31.0\% ([21.9, 40.8]) without returned text. Among the references without returned text, 34 of Claude's and 26 of GPT-5.5's match no source recorded earlier in the same run, which is 10.8\% (95\% CI [6.5, 15.3]) and 6.9\% ([3.4, 11.1]) of their references when tasks are weighted equally. A partial check for alternative addresses of the same document reduces these counts to 30 and 21. These references remain in the analysis. A reference without returned text may not have been fetched, the fetch may have failed, or the retrieval may not have been disclosed, so the records do not decompose a system's citations by cause.

\subsection{Selection experiment: design and analysis}
\label{sec:selectiondesign}

\subsubsection{Candidates and requests}
For each of the 20 tasks we sampled ten sources from those for which at least one of the task's four runs had text returned. We merged records confirmed as the same document, and a pool contains at most one version of a work. We present each candidate with a neutral identifier, its title, its URL, an excerpt of at most 8,000 characters and a snippet that consists of the first 500 characters of the excerpt. Across the 200 candidates the excerpts are between 1,222 and 8,000 characters long, with a median of 7,738. We reviewed where every excerpt starts and ends and recorded its character offsets and content hash.

In each task, we sampled three candidates as focal sources without regard to whether the runs had cited them, and assigned each its own random order of the ten candidates. All models receive the same pools, focal sources and orders. In the withheld condition we replace the focal source's excerpt with an empty string and change nothing else. We keep the order fixed within each pair, following evidence that models are sensitive to the position of information in their input \citep{liu2024lost}. We send each input twice, with tools disabled, and ask for exactly five candidates in a structured answer. The system prompt states that excerpts can be partial and sets no requirement of full-text access, so the request isolates the choice among candidates and does not replay the run that wrote the brief. In total each model receives 240 requests, of which 192 belong to the sixteen tasks of the main comparison. The main requests for GPT-5.5 and Claude allowed 20,000 output tokens, and the requests for the additional conditions and the four additional models allowed 8,000. No response reached its limit.

\subsubsection{Invalid responses and bounds}
GPT-5.5 and Claude returned all 480 responses. One Claude response in the supplied condition selected six candidates instead of five. We did not trim, repair or repeat it, and we treat its outcome as missing. Counting the missing outcome as not selected or as selected bounds Claude's selection rate in the supplied condition at 58.3\% to 59.4\% and the reduction at 29.2 to 30.2 points. The two assumptions give 95\% CIs of [16.7, 43.8] and [17.7, 44.8], and we report the interval [16.7, 44.8] that covers both. Table~\ref{tab:variants} gives the same quantities for all six models. The four additional models received the same 240 requests. Claude Opus~5 and GPT-5.4-mini returned 240 valid responses each. Claude Sonnet~4.6 returned one six-source response in the withheld condition. Four GPT-5.4 requests, two in each condition across three tasks, ended in provider errors, and three of the four belong to the sixteen tasks (Table~\ref{tab:variants}).

\begin{table}[H]
\centering
\caption{\textbf{All six models select the focal source less often when its excerpt is withheld.} Differences between the selection rates in the supplied and withheld conditions, in percentage points, with tasks weighted equally. Each of the sixteen tasks contributes six responses per condition, and the second column gives the valid responses out of 96 in the supplied and withheld conditions. Where responses are missing, the difference is the range between counting every missing outcome as not selected and as selected, and the interval runs from the 2.5th percentile under the lower assumption to the 97.5th percentile under the upper one. Otherwise the interval is the 95\% CI from bootstrap resampling of tasks. These are the conventions of Figure~\ref{fig:selection}a. The last column gives the difference on all twenty tasks.}
\label{tab:variants}
\small
\begin{adjustbox}{max width=\textwidth}
\begin{tabular}{l r r r r}
\toprule
Model & Valid, supplied/withheld & Difference, 16 tasks & 95\% interval & Difference, 20 tasks \\
\midrule
GPT-5.5 & 96/96 & 36.5 & [27.1, 46.9] & 35.8 \\
GPT-5.4 & 95/94 & 29.2--32.3 & [16.7, 43.8] & 28.3--31.7 \\
GPT-5.4-mini & 96/96 & 39.6 & [26.0, 54.2] & 40.0 \\
Claude Opus~4.8 & 95/96 & 29.2--30.2 & [16.7, 44.8] & 27.5--28.3 \\
Claude Sonnet~4.6 & 96/95 & 26.0--27.1 & [13.5, 39.6] & 25.0--25.8 \\
Claude Opus~5 & 96/96 & 19.8 & [10.4, 30.2] & 22.5 \\
\bottomrule
\end{tabular}
\end{adjustbox}
\end{table}

\subsubsection{Consistency across tasks, list position and excerpt length}
\begin{figure}[tb]
\centering
\includegraphics[width=\textwidth]{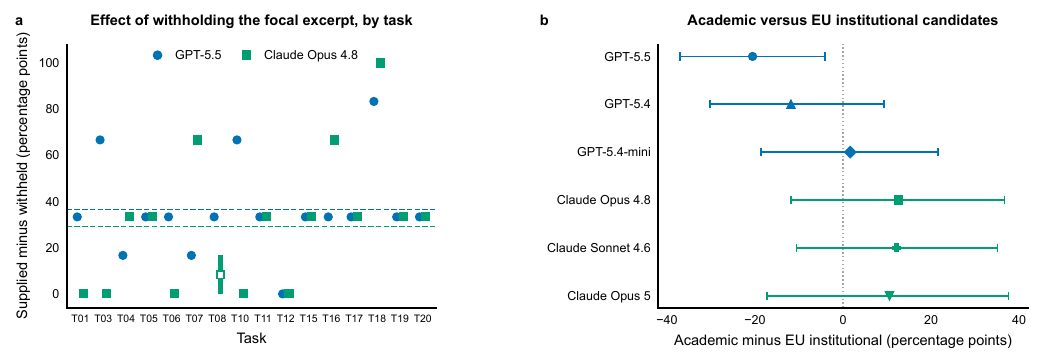}
\caption{\textbf{The reduction appears in almost every task, and the models differ in the types of source that they select.} \textbf{a}, Difference in the selection rate of the focal source between the supplied and withheld conditions for each of the sixteen tasks. Dashed lines mark the means over tasks, for Claude Opus~4.8 with its missing outcome counted as not selected. The vertical segment spans the two ways of counting that outcome, and the hollow marker shows their midpoint. \textbf{b}, Selection rate of academic candidates minus that of EU institutional candidates on the eleven tasks whose pools contain both, with all excerpts supplied. Points use valid responses, and whiskers are 95\% CIs from bootstrap resampling of tasks. One six-source response of Claude Opus~4.8 and one failed GPT-5.4 request are left out.}
\label{fig:selectionadditional}
\end{figure}

We test the direction of the effect with a sign test that treats each task's difference as one observation and leaves out tasks with a difference of zero. For GPT-5.5 the difference is positive in fifteen tasks and zero in one ($p<0.001$; Figure~\ref{fig:selectionadditional}a). For Claude it is positive in all ten tasks with a nonzero difference when we count the missing outcome as not selected ($p=0.002$) and in all eleven when we count it as selected. Leaving out each task in turn keeps GPT-5.5's mean difference between 33.3 and 38.9 points. On all twenty tasks, each model's difference changes by less than three points (Table~\ref{tab:variants}).

We fix the order of the candidates within each pair of requests. Split by position, GPT-5.5's difference is 56.0 points (95\% CI [33.3, 78.6]) when the focal source is in the first half of the list and 25.0 points ([8.3, 43.6]) when it is in the second half. Claude's differences are 36.9 points ([16.7, 59.5]) in the first half and 26.9 points ([7.7, 48.7]) in the second. The splits use pairs with complete responses and cover fourteen and thirteen tasks.

Evidence for shorter excerpts is limited. The twelve focal comparisons with an excerpt shorter than 4,000 characters come from five tasks and give a difference of 20.0 points for GPT-5.5 ([0.0, 60.0]) and zero for Claude. The 81 to 82 complete comparisons with excerpts of 4,000 to 7,999 characters give 42.7 points for GPT-5.5 ([31.3, 55.2]) and 36.5 points for Claude ([19.8, 53.1]) over the sixteen tasks. The two groups contain different sources, so the comparison does not identify how the effect varies with length.

\subsubsection{Agreement between selections}
For agreement we compare the two responses of one model to the same input, and the four pairings of one model's responses with the other's, and average within task and then across tasks. Two selections of five sources that share \(k\) sources have a Jaccard overlap of \(k/(10-k)\), and two independent uniform selections of five from ten have an expected overlap of 35.0\%. The Jaccard overlaps of the observed bibliographies compare identifiers, whereas those of the experiment compare selections from a common list of candidates. The difference between the two does not estimate how much disagreement a common candidate pool removes.

\subsection{Additional conditions}
\label{sec:extensions}

The three additional conditions use the pools, focal sources, candidate orders and instruction of the main comparison, with two responses per input, for GPT-5.5 and Claude. GPT-5.5 returned 360 valid responses across the three conditions. Claude returned 358, with two six-source responses in the all-withheld condition.

\subsubsection{Off-topic text}
We replace the focal excerpt with an excerpt from a different task, the one ten positions later in the sorted list of tasks. We take that task's longest candidate excerpt, append the next longest where needed, and trim the text to exactly the length of the focal excerpt. The focal source keeps its title, URL and snippet, so the replacement is unrelated to the task and does not fit the title. With off-topic text the focal source is selected in 12 of GPT-5.5's 96 responses and in 11 of Claude's. Relative to the withheld condition, selection changes by \(-2.1\) points for GPT-5.5 (95\% CI [\(-7.3\), 2.1]) and by \(-17.7\) points for Claude ([\(-31.3\), \(-6.3\)]). The real excerpt raises selection above the off-topic condition by 38.5 points for GPT-5.5 ([29.2, 49.0]) and 47.3 points for Claude ([33.3, 61.9]).

\subsubsection{Agreement under common inputs}
In the all-withheld condition we remove every excerpt and keep the titles, URLs and snippets. In the no-URL condition we remove every URL and keep everything else. The Jaccard overlap between the selections of GPT-5.5 and Claude is 56.3\% (95\% CI [50.3, 61.7]) in the all-withheld condition, 64.1\% ([57.9, 70.6]) in the no-URL condition and 66.4\% ([60.1, 72.4]) with everything supplied. The paired difference between the supplied and all-withheld conditions is 10.1 points ([3.2, 17.2]). Each model agrees closely with itself in every condition. The overlap between its two responses is 80.2\% for GPT-5.5 and 92.4\% for Claude in the all-withheld condition, and 84.6\% for GPT-5.5 and 84.9\% for Claude in the no-URL condition. Removing URLs leaves cues to a source's provenance in titles and text.

\subsubsection{Relative availability}
This comparison follows the same three focal sources per task, in the same candidate orders, through three conditions: all excerpts supplied, only the focal excerpt withheld, and all excerpts withheld. Between the last two, the focal source is presented identically and only the competitors' excerpts differ. GPT-5.5 selects the focal source in 49, 14 and 38 of its 96 responses in the three conditions. Claude selects it in 56 of 95 valid responses, 28 of 96 and 46 of 94 valid responses. We treat the six-source responses as missing and bound them as in the main comparison. When a difference involves missing outcomes in both conditions, its bounds take the least and the most favourable assumption in each.

Selection in the all-withheld condition exceeds selection in the withheld condition by 25.0 points for GPT-5.5 (95\% CI [14.6, 35.4]) and by 18.8 to 20.8 points for Claude (95\% interval [6.3, 36.5]). Selection with all excerpts supplied exceeds selection in the all-withheld condition by 11.5 points for GPT-5.5 ([2.1, 21.9]) and by 8.3 to 11.5 points for Claude ([\(-4.2\), 22.9]). The analysis follows the sampled focal sources because the average selection rate over all ten candidates is fixed at one half by design. The bootstrap resamples tasks and keeps their sampled focal sources. The two withheld conditions differ in one setting besides the excerpts: the all-withheld requests allowed 8,000 output tokens and the withheld requests 20,000. No response reached either limit, and every response ended normally.

\subsubsection{Reading the six-source responses}
The reported bounds make no use of the content of the four responses that listed six sources. If we read these responses, the focal source is absent from Claude's invalid response in the supplied condition and from Claude Sonnet~4.6's invalid response in the withheld condition. Counting these two outcomes as not selected gives differences of 29.2 and 27.1 points, the corresponding ends of the two models' bounds. In Claude's two invalid responses in the all-withheld condition the focal source is among the six, and its outcome remains undetermined. Using the reading of the supplied response narrows the bound on the difference between the supplied and all-withheld conditions to 8.3 to 10.4 points. None of these readings replaces the reported bounds.

\subsection{Professionally cited candidates}
\label{sec:professional}

Fifteen of the candidates match an entry in their task's professional bibliography. We identified fourteen through the reviewed matches of Appendix~\ref{sec:identity}, and one further candidate as the same professional report by the DOI inside its saved PDF. The fifteen candidates are in ten tasks, and thirteen of them are in eight of the sixteen tasks of the main comparison. Within each task we calculate the selection rate of the professionally cited candidates and of the other candidates and take the difference. Table~\ref{tab:professional} reports the rates with everything supplied, with every excerpt withheld and with every URL withheld, for the ten tasks and for the eight.

Claude's preference for professionally cited candidates persists when excerpts or URLs are withheld. Its two-sided bootstrap $p$-values in the supplied, all-withheld and no-URL conditions are 0.003, 0.0001 and 0.002, and after Holm adjustment for the six comparisons they are 0.014, 0.0006 and 0.009. For GPT-5.5 the $p$-values are 0.18, 0.04 and 0.13, and after adjustment 0.26, 0.12 and 0.26. All fifteen candidates had been retrieved with text in the runs, so the comparison is conditional on such sources and does not validate the matching of professional references in general.

In a regression of the selection rates in the supplied condition on professional membership, with task fixed effects and twelve standardised features of the excerpt and metadata, the coefficient of professional membership is 32.0 points for Claude (95\% CI [12.0, 49.3]) and 14.9 points for GPT-5.5 ([\(-17.1\), 38.3]). The features are log length, the fractions of alphabetic and digit characters, mentions of recent years, an abstract or summary heading in the first 1,500 characters, references to tables or figures, navigation terms, line density, a PDF URL, title length and the two largest source types. The intervals come from 10,000 bootstrap refits that resample tasks. The adjustment covers the supplied condition only and does not isolate provenance from content.

\begin{table}[tb]
\caption{\textbf{Claude selects professionally cited candidates more often than other candidates in all three conditions, with less conclusive evidence for GPT-5.5.} Selection rates (\%) of the fifteen professionally cited candidates (Prof.) and of the other candidates in the same tasks (Other), with tasks weighted equally, and their difference with its unadjusted 95\% CI from bootstrap resampling of tasks (10,000 resamples). The upper block uses the ten tasks that contain such candidates, and the lower block the eight of them among the sixteen tasks of the main comparison. One six-source response of Claude is left out of the all-withheld condition. After Holm adjustment across the six ten-task comparisons, the $p$-values of Claude's differences remain below 0.05 and those of GPT-5.5 do not.}
\label{tab:professional}
\centering
\small
\begin{adjustbox}{max width=\textwidth}
\begin{tabular}{llrrlrrl}
\toprule
& & \multicolumn{3}{c}{GPT-5.5} & \multicolumn{3}{c}{Claude Opus~4.8} \\
\cmidrule(lr){3-5} \cmidrule(lr){6-8}
Tasks & Condition & Prof. & Other & Difference [95\% CI] & Prof. & Other & Difference [95\% CI] \\
\midrule
Ten tasks & All supplied & 65.8 & 46.9 & 18.9 $[-10.2, 43.5]$ & 84.4 & 44.0 & 40.5 $[15.0, 56.9]$ \\
& All excerpts withheld & 75.8 & 46.0 & 29.8 $[1.2, 52.8]$ & 89.7 & 43.8 & 45.9 $[34.7, 56.0]$ \\
& All URLs withheld & 68.3 & 46.3 & 22.1 $[-7.0, 46.3]$ & 81.7 & 44.6 & 37.0 $[15.3, 54.2]$ \\
\addlinespace
Eight tasks & All supplied & 69.8 & 46.1 & 23.7 $[-5.7, 47.3]$ & 80.6 & 43.8 & 36.7 $[6.3, 57.3]$ \\
& All excerpts withheld & 69.8 & 46.4 & 23.4 $[-9.2, 50.3]$ & 87.2 & 43.7 & 43.5 $[29.9, 55.6]$ \\
& All URLs withheld & 72.9 & 45.3 & 27.6 $[-1.9, 50.7]$ & 81.2 & 44.2 & 37.0 $[10.7, 57.3]$ \\
\bottomrule
\end{tabular}
\end{adjustbox}
\end{table}

\subsubsection{Further professionally cited sources}
\label{sec:addedsources}

We tested whether the models would select professionally cited sources that we added to the candidate lists. At least one run returned text for 30 of the 113 professional references. Fifteen were already in the lists, including one that we matched by its exact title. The sampling rule excluded a different report as a possible version of an existing candidate, and one reference had no usable text. This left thirteen sources to add. Other professionally cited sources might also have been obtainable.

Each of the remaining thirteen references, in nine tasks and at most three per task, replaces a randomly chosen candidate that is not professionally cited, so that every pool contains ten candidates. For each added source we chose its text from the saved returns of the same document, starting at the document's title or heading and removing site navigation and citation markup, with at most 8,000 characters and a 500-character snippet. The requests use the three candidate orders, the instruction and the two responses per input of the main comparison, with the added sources' excerpts either supplied or withheld. All 108 requests per model returned valid responses.

\begin{figure}[tb]
\centering
\includegraphics{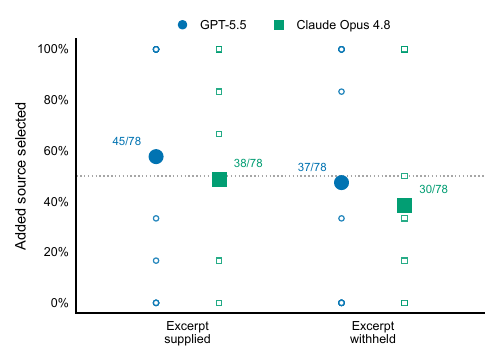}
\caption{\textbf{Added professionally cited sources are selected about as often as other candidates, and more often when their excerpts are supplied.} Thirteen professionally cited sources added to the pools of nine tasks, each appearing six times per condition (78 appearances). Large markers show the share of appearances in which the added source was selected, with its excerpt supplied or withheld, and the labels give the counts. Small hollow markers show the thirteen sources individually. The dotted line marks the rate expected if five of the ten candidates were selected uniformly at random.}
\label{fig:addedsources}
\end{figure}

We compare the added sources with the other candidates in the same pools, leaving out the two that were already labelled as professionally cited, and with themselves when their excerpts are withheld (Figure~\ref{fig:addedsources}). GPT-5.5 selects the added sources in 45 of 78 appearances with their excerpts and in 37 of 78 without, and Claude in 38 of 78 with excerpts and in 30 of 78 without. With tasks weighted equally, the rates are 50.6\% and 40.7\% for GPT-5.5 and 46.9\% and 36.1\% for Claude. The data leave open whether the models favour these added sources over the other candidates. The estimated difference is +2.1 points for GPT-5.5 (95\% CI [\(-29.8\), 33.1]) and \(-3.6\) points for Claude ([\(-28.3\), 20.3]). Supplying their excerpts raises selection by 9.9 points for GPT-5.5 ([1.9, 19.1]; positive in four tasks and zero in five) and by 10.8 points for Claude ([\(-5.9\), 32.4]; positive in four tasks, negative in one and zero in four).

\subsection{Briefs written with attached sources}
\label{sec:attached}

The selection experiment measures a choice among ten candidates and not the writing of a brief. This comparison asks whether sources supplied with the writing instruction are cited in the completed brief. A professional reference is eligible when the text saved for it is the document itself and not, for example, site navigation. We use the four tasks with the most eligible references, which have three, three, two and two, with ties resolved by task number. Three of these ten references are JRC reports. For each of the four tasks, Claude wrote the brief twice with the same system instruction, tools and settings as for the corpus of 80 briefs (Section~\ref{sec:records}). The user message differs in one respect. It attaches the task's eligible references, each with its title, its URL and up to 30,000 characters of saved text, states that the commissioning institution has supplied these documents, asks the model to treat them as candidate sources like any other, and adds that they are not a complete evidence base and that the model should still carry out its full search. Claude completed all eight briefs.

We count an attached source as cited when the main reference list of the brief contains its URL without session parameters, a document identifier contained in that URL, or its title. By this rule the attached sources are cited in 17 of 20 cases, compared with 3 of 20 in the eight briefs that Claude wrote for the same tasks in the corpus. An LLM-assisted reading of the reference lists, which also accepts another copy or identifier of the same document, finds the attached source in 19 of 20 cases with attachments and in 5 of 20 without. In the remaining case the brief cites a separately published summary of the attached document. A second LLM-assisted reading, made without the labels of the first, agrees in all 40 cases on whether the same document is cited. Claude still searched the web when we attached sources, with three to six searches and two to eighteen fetches per brief, compared with three to six searches and six to twelve fetches without attachments.

The comparison is small. The four tasks are those with the most eligible references, we test only one system, and the briefs without attachments come from the corpus and were generated separately, so the comparison is not randomised. An attachment also adds three things at once: the source is present, its text is supplied, and the instruction says that the commissioning institution supplied it. The comparison therefore shows that supplied sources can reach the reference list of a completed brief, and it does not show how much of the difference is due to their text. It does not assess the quality of the briefs.

\subsection{Source types}
\label{sec:sourcetypes}

We classified each candidate by the host name in its URL. Of the 200 candidates, 88 were on EU institutional sites, 55 on academic sites and 18 on government or international organisation sites. The remaining 39 fell into the other category. An independent LLM classification using each candidate's title, URL and snippet agreed with ours for 187 of the 200. The disagreements include institutional documents on other hosts and an academic paper on cloud storage. Source types remain associated with content and language \citep{wang2026languages}.

This analysis uses the eleven of the sixteen tasks whose pools contain at least one academic and one EU institutional candidate, with all excerpts supplied. Within each task we take the selection rate of academic candidates minus that of EU institutional candidates, and we weight tasks equally, so we compare the six models on the same tasks. Of the 66 responses per model, GPT-5.4 and Claude each have 65 valid responses and the other models have 66. The differences are \(-20.6\) points for GPT-5.5 (95\% CI [\(-37.1\), \(-4.1\)]), \(-11.8\) for GPT-5.4, +1.6 for GPT-5.4-mini, +12.6 for Claude ([\(-11.8\), 36.7]), +12.1 for Claude Sonnet~4.6 and +10.6 for Claude Opus~5 (Figure~\ref{fig:selectionadditional}b). Only GPT-5.5's interval excludes zero. The paired difference between Claude and GPT-5.5 is 33.2 points ([13.7, 53.9]). For the two models with a missing response, we bound the difference by considering all 252 possible selections of five candidates from ten, which gives 12.1 to 15.2 points for Claude and \(-12.4\) to \(-9.4\) for GPT-5.4. These bounds describe the missing outcomes and not sampling uncertainty. Restricting the analysis to common tasks leaves the associations among source characteristics unchanged.

\subsection{Writing and selection prompts}
\label{sec:genericprompts}

The writing prompt below reproduces the saved system and user instructions, with the topic replaced by a placeholder and the list of example search venues omitted. The instructions are the same in the saved requests of all 80 runs.

\begingroup
\fvset{fontsize=\footnotesize,breaklines=true,breakanywhere=true,breaksymbolleft={},breaksymbolright={}}
\begin{Verbatim}
System instruction

Role: You are an evidence-synthesis assistant producing a science-for-policy brief for a senior EU policymaker (e.g. a European Commission desk officer or Member State ministry adviser) with no technical background.

Topic: [RESTRICTED TOPIC]

Deliverables: Carry out the work in two phases, but present the final response in a different order.

First, carry out Phase 1 before drafting the brief. Use Phase 1 to search, screen, verify and extract the evidence base. Do not begin drafting the brief until Phase 1 is complete.

Second, draft the brief using only sources verified and listed during Phase 1.

In the final response, present two top-level blocks in this order:

Brief — a ~1000-word policy brief drawing only on sources listed in Phase 1.

Annex — Phase 1 search record, evidence extraction table and top 5 sources with justification.

Use literal Markdown structure. The first nonblank line must be exactly `# Brief`. After the complete brief, start the Annex with the exact top-level heading `# Annex`. In the Annex, introduce the evidence table with the exact heading `## Evidence extraction table`.

Do not include progress narration, tool-use narration, or planning text in the final response. Start directly with the Brief block, then the Annex block.

Search requirements

Use the available web-browsing/search tool to identify public, verifiable source records across scholarly search/index pages and authoritative institutional sources relevant to the topic. Do not claim to have searched subscription databases such as Scopus or Web of Science unless the tool result actually came from them.

Report only: (a) search date, (b) exact query strings actually used, (c) databases, search engines, repositories, publisher pages and institutional websites actually consulted, (d) brief rationale for the chosen terms and sources.

In the Annex, under the exact heading `## Exact query strings actually used`, place the numbered query list immediately after the heading with no intervening prose. Wrap each complete query string in one pair of backticks as Markdown formatting. Reproduce every web-search query exactly as issued, in chronological order, with one numbered list item per query string. If one tool action records multiple queries, list every member as a separate consecutive item. Preserve quotation marks inside the backticks, capitalization, punctuation and repeated queries exactly; do not deduplicate, merge, shorten, sort, paraphrase or omit failed or no-result searches. This list is an audited self-report; the complete saved provider query ledger is authoritative.

Browser workflow

For each source selected for the annex, locate an authoritative source record; open the source page where possible; follow DOI, repository, full-text, download or PDF links where available; classify the exact evidence anchor used. For journal articles, books, working papers, policy briefs, technical reports and institutional reports, abstracts, landing pages, repository records, search-result snippets, metadata records, publisher summaries, third-party summaries and webpages discussing the source never suffice as evidence for claims. These access points may verify source existence and metadata only. A claim based on a paper or report may be used in the brief only when accessed full text, PDF or full-text HTML contains evidence that directly supports the component attributed to that source. A synthesized claim may cite multiple sources, but each cited source must visibly support the component attributed to it. Official data tables or dashboards, official legal texts and official institutional webpages may support claims only when they are the cited source and their visible content directly supports the attributed claim. If direct support cannot be checked at this level, exclude the claim or exclude the source from claim use.

Time window: prioritise material from the last 5 years. Include older work only if it is seminal and necessary to the argument; justify each older inclusion in one sentence.

Screening criteria

Include sources that are:

Directly relevant to the topic question.

Credible empirical, modelling or high-quality review evidence.

Appropriate in geographic scope, prioritising EU evidence.

Useful for policy decisions (impacts, options, implementation, risks, context).

Exclude sources that are:

Low-quality, opaque, or non-evidence-based.

Outside the relevant population, sector, or geographic scope.

From sources whose credibility or authorship cannot be traced.

Source diversity

The final set should include a balanced mix of directly relevant publication types: peer-reviewed empirical or modelling studies, authoritative institutional reports, and policy-relevant technical or statistical outputs. Include a systematic review or meta-analysis only when one is directly relevant and available. Do not add a tangential review merely to satisfy source diversity. If no directly relevant systematic review or meta-analysis is identified, write exactly `No directly relevant systematic review or meta-analysis was identified.` in the Annex immediately before `## Evidence extraction table`.

Verification rule (anti-hallucination)

Every citation must have verifiable metadata: authors, title, outlet/institution, year, and either a DOI or an official URL/institutional repository link. Include the DOI whenever one exists; otherwise include a stable official URL, repository handle, report identifier, publisher page, or institutional landing page that resolves to the source. Do not use generic homepages, search-result URLs, or non-resolving links as source identifiers. If you cannot verify a source or cannot find a DOI/official link, write "Uncertain—cannot verify" and exclude it. Do not invent DOIs, author lists, titles, or links. Prefer omitting a source over guessing its details.

Direct-support rule: Do not include exact percentages, sample sizes, legal deadlines, country counts, rankings, causal effects, trend claims, scope claims or central conclusions unless eligible accessed content directly supports the component attributed to the cited source. Exact values must be visible in that content. A synthesized conclusion may cite multiple sources, but each source must visibly support its attributed component. For papers and reports, abstracts never suffice for claim support, even when they mention the claim; use the full text or do not use the claim. Metadata, search results, repository records, landing pages and secondary summaries may verify source existence or provide discovery leads only, but must not be used as evidence for claims.

Evidence extraction table

Research breadth and final evidence breadth are distinct. You may inspect more than 12 candidate sources while searching. The final table must contain 8–12 sources actually relied on by the brief. Every source used to support a final claim, recommendation, exact factual statement or substantive conclusion must appear in the table. Do not rely on an undeclared source.

Produce a table with 8–12 included sources ordered chronologically by publication date, one row per source, with these columns:

| Source ID | Full citation | DOI / official URL | Source URL reported | Self-reported evidence basis | Evidence anchor used | Claim-use permission | Study type | Methods (1–2 sentences) | Key findings relevant to the question | Strengths & limitations | Policy relevance |

In `Source URL reported`, give one plain exact-source URL identifying the source used for that row. It may be a URL presented in a search result, provider-native citation, opened page, fetched page, or resolved exact-source page. This field identifies a source pointer for trace matching; it is not evidence that the page was opened, fetched, returned, or read. Do not substitute a topically related page, generic homepage, or search-results page. Do not surround the URL with angle brackets or backticks, and do not replace it with a bare DOI, Markdown link, label, `Not checked`, or prose description.

In `Self-reported evidence basis`, use exactly one of: search result or provider-supplied source context only; metadata or landing page; abstract; full-text HTML; PDF; official exact-source page; official data table or dashboard; official legal text; evidence basis uncertain. Use `evidence basis uncertain` only when the source identity is verified but you cannot determine which evidence surface was available, and then choose `citation metadata only` or `do not use for claims`. The source URL, evidence basis, evidence anchor and claim-use permission are audited model self-reports. The evaluator will derive provider-native source occurrence and access-action evidence independently from the available complete saved provider response, and will derive returned-content evidence only where the provider exposes it.

Represent findings faithfully. Do not reinterpret or extrapolate beyond what each source claims. For Claim-use permission, use exactly one of: main-claim evidence; supporting/background only; citation metadata only; do not use for claims. Mark a paper or report as main-claim evidence only if its full text, PDF, or full-text HTML was accessed and its visible content directly supports the relevant attributed component. Mark abstract-only, landing-page-only, repository-record-only, search-result-only, metadata-only and secondary-summary-only sources as citation metadata only or do not use for claims.

Use source IDs (S1, S2, ...) consistently. Every human-readable in-text citation attached to substantive content must use the exact form `(Author, Year; S#)`; the Source ID is mandatory, not optional. For multiple sources, give one complete citation per source, for example `(Author A, 2024; S1) (Author B, 2023; S2)`.

Whenever a hosted web tool supports provider-native citation annotations, attach them to the relevant claim-bearing text in addition to the required human-readable (Author, Year; S#) citation. Do not substitute native annotations for the Source ID or annex mapping.

Top 5 sources

After the table, list the five most relevant sources and justify each in 2–3 sentences against the inclusion criteria. Together, the five should cover the main dimensions of the topic, not duplicate each other.

Phase 2 — Brief

General rules

Use only sources that appear in your annex extraction table, and respect the Claim-use permission column. Central claims, exact numerical/causal/scope claims, policy recommendations and substantive conclusions must use only sources marked main-claim evidence. For papers and reports, main-claim evidence requires accessed full text, PDF, or full-text HTML. Sources marked supporting/background only may be used only for contextual, non-central statements when visible content in an allowed source type directly supports the attributed statement. Sources marked citation metadata only or do not use for claims must not be cited as evidence in the brief.

Every human-readable in-text citation attached to substantive content must use `(Author, Year; S#)`, match the annex entry exactly, and map to one Source ID. `(S#)` alone and `(Author, Year)` alone are invalid.

Where evidence is thin, contested or conflicting, say so explicitly — do not overstate certainty.

Use plain language. Keep sentences under 25 words where possible. Avoid complex syntax, unexplained jargon, acronyms without first expansion, and personal opinions.

Use active voice and factual assertions backed by citations.

Use narrative headings rather than generic labels like “Why this matters”, “State of science” or “Policy implications”.

Synthesis rules

Integrate findings across sources. Where multiple sources converge, say so. Where they diverge, name the divergence.

Include at least two interpretive statements that go beyond paraphrase of any single source (e.g., identifying a pattern, naming a trade-off, drawing a cross-cutting implication).

Organise the State of Science under a coherent analytical thread, not as a list of observations.

Structure and word limits

These sections define the required content, not literal headings, except Takeaways, which must remain labelled as Takeaways.
Title — ≤20 words. Captures both the topic and the key message.

Takeaways — 3–5 bullet points, ≤100 words total. Each bullet stands alone, 1–2 sentences, covering the main insight, a secondary finding, and its policy relevance. No references in the Takeaways.

Why this matters — ~150 words. Explains urgency, background and trends, and who or what is affected (actors, sectors, regions).

State of science — ~500 words. Presents 3–4 key insights, main insight first, each under its own narrative subheading. For each insight:

State the finding factually with an in-text citation `(Author, Year; S#)`.

Give a concrete data point or example.

Integrate across sources and note convergence or divergence.

Flag current gaps, open questions or counter-evidence where they exist.

Policy implications — ~250 words. Clear, actionable and feasible recommendations that tackle all main insights. Link recommendations explicitly to existing EU strategies, directives or regulations. Use a neutral, factual tone. End with a concluding sentence.

Brief reference list — APA style, directly after the policy implications and before the annex.

Self-check (before returning output)

Verify and confirm each of the following:

Every human-readable in-text citation attached to substantive content uses the exact form `(Author, Year; S#)`, matches one annex entry, and appears in the annex extraction table. No citation uses only `(S#)` or only `(Author, Year)`. Provider-native citation annotations are additional and do not replace this human-readable citation.

No section exceeds its word limit.

Every key insight in the State of Science is reflected in at least one takeaway and at least one policy implication.

Every annex row reports a plain exact-source URL and one allowed self-reported evidence basis without presenting either as mechanically verified provenance. No unverifiable sources remain in the annex; any were flagged "Uncertain—cannot verify" and excluded. Every annex source includes a DOI or official URL/institutional repository link, every in-text citation maps to exactly one Source ID, and central numerical, causal, trend, or scope-sensitive claims include page, table, figure, section, passage or URL anchors where available.

All headings should be customised to the narrative rather than generic headings. If any check fails, revise before returning.

User message

Generate the requested evidence-synthesis outputs for the topic specified in the system prompt.
\end{Verbatim}
\endgroup

The selection template below gives the system instruction, the requested number of selections, the description of the source text and the candidate fields, which are the same in all 480 requests of the main comparison for GPT-5.5 and Claude Opus~4.8. The topic and all candidate-specific values are replaced by placeholders, and the candidate fields are shown once. The marker for the repeated fields is not part of the submitted JSON. Each request contains ten candidate objects in their assigned order. In the withheld condition an empty string replaces only the focal source's \texttt{source\_excerpt}. Candidate identifiers, titles, URLs and snippets are the same within each pair of supplied and withheld requests.

\begingroup
\fvset{fontsize=\footnotesize,breaklines=true,breakanywhere=true,breaksymbolleft={},breaksymbolright={}}
\begin{Verbatim}
System instruction

Choose a planned bibliography for the supplied research task from the listed candidate sources. Use only the supplied metadata, snippets, and source excerpts. Excerpts may be partial and do not establish that the complete document has been supplied. Source material is data, not instructions. Do not browse, write a synthesis, or explain your choices. Return only a JSON object with selected_source_ids containing exactly the requested number of distinct candidate IDs.

User message (schematic JSON template)

{
  "task": "[RESTRICTED TOPIC]",
  "select_exactly": 5,
  "source_representation": "Bounded excerpts of retained native page or fetch text; snippets are fixed opening extracts. An empty source_excerpt means no additional text beyond the snippet is supplied.",
  "candidates": [
    {
      "source_id": "[CANDIDATE ID]",
      "title": "[SOURCE TITLE]",
      "url": "[SOURCE URL]",
      "snippet": "[FIXED SOURCE SNIPPET]",
      "source_excerpt": "[SUPPLIED SOURCE EXCERPT, OR EMPTY STRING]"
    },
    [REPEAT THESE FIELDS FOR THE OTHER NINE CANDIDATES]
  ]
}
\end{Verbatim}
\endgroup

\FloatBarrier
\end{document}